\documentclass[pdflatex,sn-apa]{sn-jnl}
\usepackage{amsmath,amsthm,amssymb}
\usepackage{graphicx}%
\usepackage{multirow}%
\usepackage{amsmath,amssymb,amsfonts}%
\usepackage{amsthm}%
\usepackage{mathrsfs}%
\usepackage{comment}
\usepackage[title]{appendix}%
\usepackage{xcolor}%
\usepackage{textcomp}%
\usepackage{manyfoot}%
\usepackage{booktabs}%
\usepackage{algorithm}%
\usepackage{algorithmicx}%
\usepackage{algpseudocode}%
\usepackage{listings}%
\usepackage{natbib}
\usepackage{hyperref}
\usepackage{bbm}
\usepackage{tikz}
\newcommand{\doop}{\operatorname{do}}
\usetikzlibrary{arrows,positioning}

\theoremstyle{thmstyleone}

\newtheorem{proposition}{Proposition}
\newtheorem{theorem}{Theorem}
\newtheorem{corollary}{Corollary}
\newtheorem{definition}{Definition}
\newtheorem{remark}{Remark}
\newtheorem{example}{Example}

\begin{document}

\title{Acting on an Observational Log: Offline Reinforcement Learning Agents Cannot Identify What Their Actions Cause from the Log Alone}

\author{\fnm{Mauricio} \sur{Gonzalez-Soto}%
  \,\href{https://orcid.org/0000-0003-2668-9013}{\textsuperscript{0000-0003-2668-9013}}}
\email{mauricio.gonzalez.soto@tec.mx}

\affil{%
  \orgname{Tecnologico de Monterrey},
  \orgaddress{\city{Monterrey}, \state{Nuevo León}, \country{Mexico}}}

\abstract{
When an agent acts, we normally take it to be doing something to the world rather than observing it. Reinforcement learning inherits this way of speaking and routinely reads the transition kernel \(P(s'\mid s,a)\) as a description of what the action produces. This reading is harmless when it is stipulated as part of the model, but it becomes a substantive claim when it is inferred from data. An offline agent never intervenes while it learns, and in the large-sample limit the one-step content of its log is an observational kernel \(P_{\mathrm{obs}}(s',a\mid s)\); we ask whether this kernel determines the interventional law \(P(s'\mid \doop(a),s)\). We first give two finite causal graphical models that induce the same observational kernel but disagree under intervention: in one the logged action causes the next state; in the other a latent variable drives both, and the action does nothing. We then show that the same ambiguity arises for every observational kernel, and that a two-step version, in which the confounder is affected by the earlier action, does not repair it. Confounding of this kind is standard in causal inference; our concern is what it implies for offline agency. We separate execution, the capacity to set the action variable, from warrant, evidence that settles at least one comparison between the consequences of the available actions. A deployed offline agent satisfies the first condition but not the second: its log cannot establish that its actions differ in their causal consequences, that they are equivalent, or that one is better.
}


\maketitle

\section{Introduction}
\label{sec:introduction}
Acting in the world is usually understood causally: What happens if I press the brake pedal? Will taking this medication improve my condition? Will increasing the price of a product reduce its demand? When we ask questions of this kind we do not take our options to be \textit{passive} observations, but rather things \textit{we do} to the environment \citep{hagmayer2007beyond,hagmayer2009decision,hagmayer2013repeated,GonzalezSoto2026Choosing}. There is evidence that people conceive their own choices as interventions and that they learn and use causal relations in sequential decision-making problems \citep{hagmayer2009decision,hagmayer2013repeated}. If the action is changed, then, at least in the cases that matter for decision-making, something about the world may change as well.

Reinforcement Learning (RL) is a branch of machine learning concerned with how an agent can learn to make decisions through interaction with an environment \citep{sutton2018reinforcement}. Unlike approaches in which learning consists primarily of identifying patterns in a given dataset, RL considers agents that must choose actions, experience their consequences, and use this experience to improve their future decisions. The problem is not to predict what will happen, but to learn what to do in order to achieve some objective. In this sense, RL provides a mathematical framework for studying how experience can guide behavior in sequential decision-making problems.

The standard mathematical framework for RL is a Markov Decision Process (MDP), in which an agent selects actions, observes new states and rewards, and learns a policy that guides its future behavior. Central to this framework is the \textit{transition probability kernel} \(P(s’\mid s,a)\), which gives the probability of moving to state \(s'\) after action \(a\) is taken in state \(s\) \citep{sutton2018reinforcement,puterman1994markov}. In many applications, however, this kernel is not interpreted merely as a conditional probability, but causally: \(a\) represents something the agent \textit{does} to the environment, and \(P(s’\mid s,a)\) describes the consequences of that action.

There is no conceptual difficulty in adopting this causal interpretation of the transition kernel when it is explicitly stipulated as part of the model. If the MDP is already given as a causal model of the environment, then the transition kernel may be written as
\[
P(s'\mid s,a)=P(s'\mid \doop(a),s).
\]
The problem arises when this causal interpretation is inferred from observational data alone, rather than stipulated as part of the model.

In offline RL \citep{Levine2020OfflineRL}, the agent does not learn by intervening on the environment, but rather it receives a fixed log of trajectories generated by some data-collection mechanism. The log records states, actions, rewards, and next states, but it does not, by itself, establish whether the observed relationships between actions and subsequent states reflect their causal effects. In the large-sample limit, the one-step information in the log can be summarized by an observational kernel
\[
P_{\mathrm{obs}}(s',a\mid s),
\quad\text{and hence by}\quad
P_{\mathrm{obs}}(s'\mid s,a)
\]
whenever \(P_{\mathrm{obs}}(a\mid s)>0\). The question is whether this observational object identifies the interventional transition law:
\[
P(s'\mid \doop(a),s).
\]
Put differently: does observing what happened after logged actions tell the agent what would happen if it were to set the action itself?

Woodward's barometer provides a familiar illustration: someone who only observes the needle and the weather will see that low readings and storms occur together. That record is compatible with a world in which forcing the needle down brings a storm, and with a world in which the needle is only a symptom of atmospheric pressure. An offline agent faces an analogous problem: from the observational record alone, it cannot determine whether its recorded actions cause subsequent states or merely predict them \citep{woodward2003making}.

We will show that the same observational kernel can be generated by causal models in which the recorded action is a genuine cause of the next state, and by models in which the action is only a proxy for latent factors that also affect the next state. Hence, the offline kernel does not determine whether \(P_{\mathrm{obs}}(s'\mid s,a)\) captures what acting would bring about, or merely records how actions and outcomes covaried under the logging mechanism.

\subsection{The difference between Control to Intervention}
The distinction between observing an action and intervening on an action is well established in causal inference. In a causal graphical model, \(P(y\mid x)\) and \(P(y\mid \doop(x))\) need not coincide, and identifying the latter from observational data requires additional causal assumptions \citep{pearl2009causality,hernan2020causal}. The same distinction arises in the notation used in RL. Writing \(P(s'\mid s,a)\) does not, by itself, establish whether \(a\) is an observed variable, a controlled input, or an intervention.

This distinction is important because causal and associative information play different roles in decision-making. Associative information describes how variables co-vary in the data, whereas causal information concerns what would change under an intervention. On manipulationist accounts, causal claims concern what would happen under suitable manipulations \citep{woodward2003making}. In causal decision theory, actions are evaluated by their causal consequences, rather than solely by their evidential correlations with outcomes \citep{pearl2009causality,joyce1999foundations,stern2017interventionist}. Offline RL faces an analogous tension: the agent observes actions and outcomes in a log, but evaluating the consequences of its own actions requires information about what would happen under intervention.

Thus, interpreting \(P(s'\mid s,a)\) as \(P(s'\mid \doop(a),s)\) requires more than the observational conditional probability alone. In particular, the action must admit an interventionist interpretation, and the relationship between the observational and interventional distributions must be justified by appropriate causal assumptions. One sufficient condition is that, conditional on the current state \(S_t\), there is no remaining confounding between the action \(A_t\) and the next state \(S_{t+1}\). Under suitable consistency and positivity assumptions, this allows the observational transition kernel to identify the corresponding interventional distribution. We formalize these distinctions within the causal graphical framework of Section~\ref{subsec:cgms}.

\subsection{Our Contribution}
We formulate the previous issue as an identifiability problem. The object provided by the offline interface is \(P_{\mathrm{obs}}(s',a\mid s)\). The object of interest for evaluating the causal consequences of actions is \(P(s'\mid \doop(a),s)\). We ask whether the second object is determined by the first one, uniformly over the causal models compatible with the log.

We give an explicit finite counterexample. Two causal graphical models with the same observed variables \((S_t,A_t,S_{t+1})\) induce the same observational kernel but disagree about what happens under intervention on \(A_t\). The same log is compatible with a world in which actions matter and with a world in which they are inert. Therefore, the interventional transition law is not identifiable from the offline kernel alone. A reader may object that the confounded model fails to be a legitimate MDP; Section~\ref{subsec:markov} takes up this objection.

Our counterexample involves a single decision, so one may suspect that the difficulty is an artifact of the one-step setting. Section~\ref{subsec:sequential} shows that this is not the case. We construct a two-step environment in which the latent variable that confounds the second action is itself affected by the first, a configuration known in longitudinal causal inference as treatment-confounder feedback. The temporal structure does not resolve the identification problem. If the confounder were observed, the effect of the second action could be identified through the \(g\)-formula under appropriate consistency, positivity, and sequential exchangeability assumptions. When the confounder remains latent, however, the observed trajectory distribution does not identify that effect.

Temporal structure also introduces the possibility of accumulation. Section~\ref{subsec:compounding} shows that when copies of the same construction are chained across stages,the gap between the advantage that the observational transitions attribute to the best policy and the actual interventional advantage grows with the horizon.

Hidden confounding is, of course, a standard phenomenon in causal inference; what interests us here is what this standard non-identifiability implies for offline agency. Under the canonical offline interface, the agent may later act by setting \(A_t\), but the log does not tell it what such a setting causes. Thus, the agent is not merely uncertain about the best action; it may be uncertain about whether its available actions are causally different options at all.

Corollaries~\ref{cor:universal} and~\ref{cor:equivalence} extend the construction to every observational kernel: the models compatible with any log include one in which all actions are causally equivalent and others in which two given actions differ in value by at least \(1/2\). In order to state what this means for agency, Section~\ref{sec:background} separates two conditions that are usually taken together, namely that the agent's actions are genuine interventions (execution), and that its evidence settles at least one comparative question about what those interventions bring about (warrant).

We summarize the diagnosis as follows: offline reinforcement learning agents may be interventional in execution, but observational data alone cannot justify their causal interpretation of action.

\subsection{Related Work}
\label{subsec:related}
The relationship between reinforcement learning and causal reasoning has received increasing attention. In online RL, agents interact with their environments and may obtain information about the consequences of their own interventions. This provides a natural connection between learning through interaction and causal reasoning, although interaction alone does not guarantee causal identifiability \citep{schulte2024why,gasse2021causal,cai2024learning}. Our focus is different: we consider the offline setting, where the agent learns from a fixed collection of trajectories without interacting with the environment during training.

Offline RL faces well-known statistical difficulties, including distribution shift, limited coverage, and extrapolation error \citep{Levine2020OfflineRL,fujimoto2019off,kumar2020conservative}. Our concern is distinct from these problems. Even with unlimited observational data and adequate support, the observational transition kernel need not identify the corresponding interventional distribution. The difficulty is therefore not necessarily one of estimation, but of causal identifiability.

A growing literature incorporates causal structure into reinforcement learning through causal graphs, structural assumptions, instrumental variables, proxy variables, or interventional data \citep{bareinboim2024introcrl,deng2023causalRLsurvey,gasse2021causal,liao2024ivvi}. Within offline RL, hidden confounding has been addressed using instrumental variables, deconfounding assumptions, and uncertainty quantification \citep{liao2024ivvi,pace2024delphic}. These approaches investigate how additional assumptions or information can support causal learning. Our question concerns what can be established before such assumptions or information are introduced: what is identified when the observational kernel is the only available interface to the environment?

Finally, our sequential construction connects to longitudinal causal inference, particularly to treatment-confounder feedback, where time-varying confounders are themselves affected by earlier treatments \citep{robins1986new,hernan2020causal}. Under appropriate consistency, positivity, and sequential exchangeability assumptions, the \(g\)-formula identifies causal effects when the relevant confounders are observed. Proposition~\ref{prop:sequential} illustrates how identifiability can fail when such confounders remain latent.

\subsection{Organization of the paper}
The rest of the paper is organized as follows. Section~\ref{sec:background} reviews background on offline RL, causal graphical models, Pearl's causal hierarchy, and causal decision theory under causal uncertainty. 
Section~\ref{sec:main} formalizes the identifiability problem, presents the main
non-identifiability result, and extends it to a sequential environment with
treatment-confounder feedback. Section~\ref{sec:discussion} discusses implications for causal RL, model-based offline methods, and philosophical interpretations of artificial agency. Section~\ref{sec:conclusion} concludes.

\section{Background and Preliminaries}
\label{sec:background}
\subsection{Offline Reinforcement Learning}
We adopt the standard Markov Decision Process (MDP) formulation used in the RL literature. An MDP is a tuple $(S,A,P,R,\gamma)$ with finite state space $S$, finite action space $A$, transition kernel $P(s' \mid s,a)$, reward function $R:S\times A\to\mathbb{R}$, and discount factor $\gamma\in[0,1)$ \citep{puterman1994markov,sutton2018reinforcement}. A (stationary) policy $\pi$ maps states to distributions over actions and induces a Markov chain over $S$ with value function
\[
V^\pi(s)
\;=\;
\mathbb{E}_\pi\!\left[\sum_{t=0}^\infty \gamma^t R(S_t,A_t)\,\Big|\,S_0=s\right].
\]

In \emph{online} RL, the agent repeatedly interacts with the environment: it selects actions, observes next states and rewards, and can adapt its policy as new data arrive. Classical convergence results for temporal-difference methods such as Q-learning are formulated in this interactive setting.

In \emph{offline} (batch) RL the situation is different: the agent is given a fixed dataset of experience and cannot actively explore \citep{Levine2020OfflineRL,lange2012batch,fujimoto2019benchmarking}. Formally:

\begin{definition}[Offline MDP interface]
An \textbf{offline MDP interface} consists of a finite state space \(S\), a finite action space \(A\), a reward function \(R:S\times A\to\mathbb{R}\), a discount factor \(\gamma\in[0,1)\), and a dataset of logged one-step transitions or trajectories generated by an unknown data-collection mechanism.

For the purposes of this paper, we summarize the large-sample observational content of such data by a conditional array
\[
P_{\mathrm{obs}}(s',a\mid s),
\]
defined for states \(s\) with positive probability under the logging process, and the derived conditional
\[
P_{\mathrm{obs}}(s'\mid s,a)
\]
whenever \(P_{\mathrm{obs}}(a\mid s)>0\).

We call the induced action distribution
\[
\beta(a\mid s):=P_{\mathrm{obs}}(a\mid s)
\]
the \emph{behavior policy}, and we denote the logged dataset by
\(\mathcal D_\beta\). We emphasize that \(\beta\) is defined here as an
observational object: it records how actions were distributed in the log,
without commitment to the mechanism that produced them.

\medskip
\noindent\textbf{Interface assumption.}
We assume that, beyond the observed variables \((S_t,A_t,S_{t+1})\), no additional measured covariates are available to the agent.
\end{definition}

Offline RL methods differ in how they use the log: some fit an explicit
transition model, others estimate value functions or constrain policy
improvement to the support of the behavior data. For our purposes, these
algorithmic differences are secondary. The common interface is observational:
the agent has access to trajectories generated by a behavior mechanism, not to
new interventions performed during learning. The algorithmic literature focuses primarily on statistical issues: distributional shift between the state-action pairs covered by the behavior policy $\beta$ and those induced by the learned policy $\hat{\pi}$, extrapolation error for out-of-distribution actions, and instability of value estimates when $\hat{\pi}$ leaves the support of $\mathcal{D}_\beta$ \citep{fujimoto2019off,kumar2020conservative,Levine2020OfflineRL,prudencio2022offline,he2023offline}. 

In this work we keep the algorithmic details abstract and concentrate on a more basic question: under what conditions, if any, can the observational object $P_{\text{obs}}(s'\mid s,a)$ be interpreted as an \emph{interventional} distribution $P(s'\mid\doop(a),s)$?

\subsection{Causal Graphical Models}
\label{subsec:cgms}
We work in the causal graphical framework of \citet{spirtes2000causation}. More precisely, we work with \emph{causal Bayesian networks}: a DAG together with a family of probability kernels satisfying the causal Markov condition, equipped with an intervention operator defined by the standard graph-surgery / truncated
factorization procedure \citep{spirtes2000causation,pearl2009causality,koller2009probabilistic,Sucar2021PGM}.

Let $V = \{X_1, \ldots, X_n\}$ be a set of random variables and $G = (V,E)$ a directed acyclic graph (DAG) with parent set $\mathrm{Pa}(X_i)$ for each node $X_i$.

\begin{definition}[Causal graphical model]
A \textbf{causal graphical model} is a directed acyclic graph \(G=(V,E)\), possibly with latent variables, together with a family of local probability kernels \(\{P(x_i\mid \mathrm{Pa}(X_i))\}_{i=1}^n\) such that the induced joint distribution factorizes as
\[
P_\mathcal{G}(x_1,\dots,x_n)=\prod_{i=1}^n P_\mathcal{G}(x_i\mid \mathrm{Pa}(X_i)).
\]
\end{definition}

When every common cause of two or more observed variables is itself observed, we say that the model is \emph{causally sufficient}. When this fails, some common causes are latent, and the observed distribution may require augmenting the graph with unobserved variables or working with acyclic directed mixed graphs; we loosely refer to such situations as \emph{confounded}. The contrast between causally sufficient and confounded models is central to our non-identifiability result: both types of graphs can induce the same observational kernel $P_{\text{obs}}(s',a\mid s)$ while disagreeing on interventional quantities.

Interventions are defined in this framework by graph surgery and a corresponding truncated factorization.

\begin{definition}[Intervention (graph surgery / truncated factorization)]
Let \(\mathcal{G}=(V,E,P_\mathcal{G})\) be a causal graphical model, let \(X_J\subseteq V\), and let \(x_J\in\mathrm{Val}(X_J)\). The intervention \(\doop(X_J=x_J)\) produces a manipulated model in which the variables in \(X_J\) are set exogenously to \(x_J\), and the conditional factors associated with \(X_J\) are replaced by degenerate point masses at \(x_J\).

The resulting interventional distribution is
\[
P_\mathcal{G}\!\bigl(x_{V\setminus J}\mid \doop(X_J=x_J)\bigr)
=
\prod_{X_i\notin X_J}
P_\mathcal{G}\!\bigl(x_i \mid \mathrm{Pa}_{G}(X_i)\bigr)\Big|_{X_J=x_J}.
\]
That is, the factors for the intervened variables are removed, and the intervention values \(x_J\) are substituted into the remaining factors.
\end{definition}

In what follows we will consider causal graphical models over variables of the form $(S_t,A_t,S_{t+1},U)$, where $S_t$, $A_t$ and $S_{t+1}$ are observed and $U$ denotes possible latent variables (e.g., unmeasured aspects of the environment or of the behavior mechanism).

\subsection{Pearl's Causal Hierarchy}
\label{subsec:hierarchy}
While we work in the graphical tradition of \citet{spirtes2000causation}, we will use Pearl's \emph{causal hierarchy} in order to organize the discussion \citep{pearl2009causality,bareinboim2022hierarchy}. Let \(O\) denote the observed variables. The hierarchy classifies queries according to the type of information they require:

\begin{enumerate}
\item \textbf{Level~1 (Association).} Queries about observational distributions such as \(P(y\mid x)\), conditional independences, and predictions under passive observation. These are functionals of the observational distribution \(P(O)\) and, in principle, estimable from observational data alone.
    \item \textbf{Level~2 (Intervention).} Queries about the effects of external manipulations, written $P(y\mid\doop(x))$. In the graphical framework, these correspond to distributions obtained by surgery on $G$ as described above. In general, Level~2 quantities cannot be written as functionals of $P(O)$ without additional graphical assumptions.
    \item \textbf{Level~3 (Counterfactuals).} Queries about hypothetical alternatives, such as $P(Y_x = y \mid X=x',Y=y')$, which reason jointly over multiple (incompatible) interventions. These require more structure than we will need here.
\end{enumerate}

Informally, the Causal Hierarchy says that information at a lower level is typically insufficient to identify quantities at a higher level. For instance, the observational distribution over the observed variables does not, in general, determine \(P(Y\mid\doop(X))\) in causal models with latent variables. Identification results in causal inference specify conditions under which such a Level~2 quantity \emph{can} nevertheless be expressed as a functional of $P(O)$, for example via backdoor or frontdoor adjustments \citep{tian2002general,hernan2020causal,imbens2015causal}.

\subsection{Manipulationist Accounts of Causation and Interventions}
Our use of Pearl's $\doop(\cdot)$-operator can be situated within a broader family of manipulationist accounts of causation in philosophy of science. On these views, causal claims are intimately tied to patterns of counterfactual dependence under hypothetical manipulations: to say that $X$ causes $Y$ is, roughly, to say that suitably idealized interventions on $X$ would bring about changes in $Y$ \citep{woodward2003making}. Pearl's structural causal models provide one influential formalization of this idea, where interventions are represented by modifying the structural equations and the corresponding graphical structure \citep{pearl2009causality}. 

The standard interpretation of actions in RL as interventions fits naturally within this manipulationist framework: an action $a$ in state $s$ is taken to correspond to an intervention that sets the $A_t$-variable to $a$, yielding an interventional distribution $P(s_{t+1} \mid \doop(A_t=a), s_t=s)$. 

This reading, however, fixes only the \emph{execution} of an action
(how it is brought about) and is silent on how an agent's choice \emph{among} actions is warranted. An agent that optimizes over a set of actions treats those actions as alternatives whose consequences are relevant to its choice, even if some or all of them turn out to be causally equivalent. What follows is the minimal evidential counterpart of that commitment. The condition does not require the agent to know the interventional
law, nor to side with causal over evidential decision theory. It
requires, however, that the available evidence and background knowledge
settle at least one qualitative comparison between the consequences of
alternative interventions.

\begin{definition}[Execution and warrant]
\label{def:causalagent}
Let an agent act in an environment, let \(\mathfrak M\) be the class
of causal models consistent with its background knowledge, and let
\(\mathcal E\) denote the evidence on which it grounds its policy.
Its selection of actions is:
\begin{enumerate}
\item[(E)] \textbf{Manipulative}, when its actions are exogenous
settings of the action variable, that is, genuine interventions
\(\doop(A_t=a)\), rather than passive draws from the mechanism
that generated \(\mathcal E\).

\item[(W)] \textbf{Causally warranted}, when \(\mathcal E\), together
with the agent's background knowledge, settles at least one comparative
causal question about its available actions in the sense that every model in \(\mathfrak M\) compatible with \(\mathcal E\) gives the same answer to it: that two of them produce
different interventional distributions, that they produce the same one,
or that one of them yields a strictly higher expected utility than
another. Settling such a question does not require point identification
of the interventional laws.
\end{enumerate}
We call the agent a \emph{full causal agent} when both conditions hold.
\end{definition}

The distinction between (E) and (W) separates the causal status of an agent’s actions from the epistemic justification of its choices. An agent may genuinely intervene on its environment without possessing evidence that supports its causal interpretation
of the available actions. Conversely, causal evidence may support
comparisons among interventions even when their precise effects
remain unidentified. The following examples illustrate the distinction.

\begin{example}[Partial identification and causal warrant]
\label{ex:partial-warrant}
Suppose an agent can choose between two actions \(a_1\) and \(a_2\),
and let \(Y\in\{0,1\}\) denote a desirable outcome. Assume that
the evidence, together with the agent's background knowledge,
restricts the interventional probabilities to
\[
P(Y=1\mid\doop(a_1))\in[0.7,0.9],
\qquad
P(Y=1\mid\doop(a_2))\in[0.1,0.4].
\]
Neither interventional probability is point identified. Nevertheless,
every causal model compatible with the evidence agrees that
\(a_1\) yields a higher probability of the desirable outcome
than \(a_2\). The agent therefore has comparative causal warrant
for preferring \(a_1\), even though the precise interventional
distributions remain unknown.

Likewise, evidence establishing that
\[
P(Y\mid\doop(a_1))=P(Y\mid\doop(a_2))
\]
across all compatible causal models would warrant treating the
two actions as causally equivalent with respect to \(Y\).
\end{example}

\begin{example}[Observational equivalence without an identified causal ordering]
\label{ex:no-warrant}
Consider two causal models \(M_1\) and \(M_2\) that induce
the same observational distribution over the logged variables.
For concreteness, take the log used in the proof of
Theorem~\ref{thm:main}, in which \(a_1\) is logged with probability
\(0.7\), and \(P_{\mathrm{obs}}(Y=1\mid a_1)=0.8\) and
\(P_{\mathrm{obs}}(Y=1\mid a_2)=0.3\), reading \(Y=1\) as reaching
\(s_1\). Suppose that the interventional predictions of the two
models are
\[
\begin{aligned}
M_1:\quad&
P(Y=1\mid\doop(a_1))=0.8,
&
P(Y=1\mid\doop(a_2))=0.3,
\\
M_2:\quad&
P(Y=1\mid\doop(a_1))=0.6,
&
P(Y=1\mid\doop(a_2))=0.7.
\end{aligned}
\]
Model \(M_1\) is the causally sufficient reading of the log. Model
\(M_2\) is a confounded model in which the action still affects the
outcome, but the latent variable that drives the logged action also
drives the outcome.\footnote{Let the latent variable \(U\) encode the
pair of outcomes that each unit would have under \(a_1\) and under
\(a_2\), and let the logged action and the outcome both depend on
\(U\), with the action also affecting the outcome. Among units logged
with \(a_1\), let the fraction that would reach \(Y=1\) under \(a_2\)
be \(61/70\); among units logged with \(a_2\), let the fraction that
would reach \(Y=1\) under \(a_1\) be \(2/15\). The observed
conditionals are unchanged, and
\(P(Y=1\mid\doop(a_1))=0.7\cdot 0.8+0.3\cdot 2/15=0.6\),
\(P(Y=1\mid\doop(a_2))=0.7\cdot 61/70+0.3\cdot 0.3=0.7\).}
If the available evidence cannot distinguish these models,
it cannot establish which action is causally preferable.
The agent may still execute either action as a genuine intervention, thereby satisfying (E), but the observational evidence does not justify preferring either action on causal grounds.

This illustrates a failure to identify the ordering of the
actions, rather than merely a failure to identify their
individual interventional distributions.
\end{example}

Condition~(W) is comparative rather than quantitative. It does not
require point identification of any interventional law: partial
identification or bounds may suffice, provided that they settle at least
one qualitative relation between the available interventions. The
relevant question is not whether the agent knows exactly what each action
would cause, but whether its evidence, together with its background
knowledge, determines whether the available actions differ in their
causal consequences and, when they do, how those consequences compare.
Such information may establish a causal ordering, rule out causal
equivalence, or establish equivalence itself. Constraints that only limit
the size of a difference, while leaving open both its sign and the
possibility that there is no difference at all, do not suffice for (W),
even when they are tight: an agent that knows the difference to lie in
\([-0.01,0.01]\) has precise quantitative information, but it has not
settled any of the three comparative questions. We adopt the qualitative
formulation because it is the one an optimizing agent needs in order to
prefer one action to another; as Corollary~\ref{cor:equivalence} shows,
our verdict does not depend on excluding quantitative relaxations. Bounds on individual interventional laws, such as those discussed in Remark~\ref{rem:bounds}, satisfy (W) only insofar as they imply informative constraints on these comparisons.

Condition~(W) is relative to \(\mathfrak M\), and hence to the agent's
background knowledge. The same evidence may constrain comparative causal
hypotheses within a restricted class of models while leaving them unresolved
within a larger class. An agent may therefore possess causal warrant partly
in virtue of what it already knows about its environment; in that case,
the justification is supplied jointly by this knowledge and by
\(\mathcal E\). In particular, we distinguish between causal warrant
available to the agent from its background knowledge and causal warrant
contributed by the observational log itself; our results concern the latter.
Whether an offline log provides such warrant in the absence of additional
causal assumptions is not settled by the definition itself. This is the
question we examine in Section~\ref{sec:main}. We use
\emph{warrant} and \emph{justification} interchangeably.

\subsection{Causal Decision Theory with Unknown Structure}
\label{sec:cdt-unknown}
Classical decision theory provides a representation theorem for rational choice under \emph{associative} uncertainty: under suitable coherence axioms, a decision-maker must choose actions that maximize expected utility with respect to some probability measure over consequences, either taken as objective or as a subjective prior \citep{bernardo1994bayesian,gilboa2009theory}. This covers both the von Neumann-Morgenstern and Savage settings, but remains silent on the \emph{origin} and \emph{interpretation} of the action-outcome probabilities $P(c \mid a)$: nothing in the classical theory forces these to be causal rather than merely observational or evidential.

Causal decision theory (CDT) replaces $P(c\mid a)$ with interventional quantities $P(c \mid \doop(a))$, evaluated in a causal model that encodes how actions bring about consequences. Pearl's version of CDT considers a decision-maker who knows the causal graphical model $G$ relating actions and outcomes; under the usual rationality axioms, the optimal action is obtained by maximizing expected utility with respect to $P_G(c \mid \doop(a))$ \citep{pearl2009causality}. Intuitively, the agent should choose as if she were computing the expected utility of each \emph{intervention} $\doop(a)$ on the known model.\footnote{See also \citet{joyce1999foundations} and \citet{stern2017interventionist} for related formulations.}

In many realistic settings, however, the decision-maker does not know the true causal structure of the environment. \citet{GonzalezSoto2026Choosing} study a setting in which the agent's causal uncertainty is represented by a probability distribution over a family \(\mathcal{M}\) of candidate causal models \(m\), each of which determines an interventional distribution \(P_m(c\mid \doop(a))\). Under the classical coherence axioms, supplemented by an axiom that identifies choosing an action with intervening on the true causal model of the environment, the preference relation is represented by the following decision
criterion:
\begin{equation}
a^* \;=\; \arg\max_{a \in A} 
\sum_{c \in C} u(c) 
\left(
\sum_{m \in \mathcal{M}} P_m(c \mid \doop(a))\,P_{\mathcal{M}}(m)
\right),
\label{eq:cdt-unknown}
\end{equation}
where $u$ is a utility function over consequences and $P_{\mathcal{M}}$ is the
agent's prior over the candidate causal models.

Equation~\eqref{eq:cdt-unknown} provides a normative benchmark for rational choice under causal uncertainty: given interventional distributions within each candidate model and a prior over causal structures, a rational agent should evaluate actions via a \emph{mixture of interventional models}. It must be kept in mind that the criterion has two ingredients, which play different roles. The inner terms \(P_m(c\mid \doop(a))\) are fixed by each candidate model \(m\), so they can be computed as soon as the model is given. The weights \(P_{\mathcal M}(m)\), on the other hand, express how much credence the agent gives to each candidate, and it is by updating them that evidence about the environment enters the evaluation. For an offline agent, then, the relevant question concerns the weights: whether the log helps the agent decide which candidate models, and therefore which interventional terms, it should rely on. This question is closely tied to the identifiability problem of Section~\ref{sec:main}. If all the causal models compatible with the log agree on the interventional terms, the weights make no difference to the evaluation; if they disagree, the log would have to discriminate among them. We return to Equation~\eqref{eq:cdt-unknown} in Section~\ref{subsec:agent-spectator}, once the answer is available.

\section{Problem Statement and Main Theorem}
\label{sec:main}
We summarize the offline data by the conditional array
\[
P_{\mathrm{obs}}(s',a\mid s),
\quad\text{with marginal}\quad
P_{\mathrm{obs}}(a\mid s)
\quad\text{and derived conditional}\quad
P_{\mathrm{obs}}(s'\mid s,a),
\]
assuming no additional observed variables beyond \((S_t,A_t,S_{t+1})\) and no a
priori restrictions on the latent causal structure beyond consistency with the
observed distribution. We refer to this setting as the \emph{canonical offline
interface}. For the formal results we take the conditional array
\(P_{\mathrm{obs}}(\cdot,\cdot\mid s)\) as given at every state \(s\in S\),
including states that the logging process may never visit. This grants
the agent at least as much information as any actual log would. Since our
results are negative, the concession can only strengthen them: two models
that agree on the kernel at every state agree, a fortiori, on the states
that the log covers, and in each of our constructions the interventional
disagreement occurs at a state that the log covers. In the terms of Definition~\ref{def:causalagent}, this corresponds
to the case in which the agent's background knowledge imposes
no additional causal restrictions beyond membership in the broad
model class \(\mathfrak M_{S,A}\) defined below.
 
\begin{definition}[Model class and compatibility]
\label{def:modelclass}
Let \(S\) and \(A\) be finite state and action spaces, respectively,
and let \(\mathfrak M_{S,A}\) denote the class of causal graphical
models whose observed variables are
\((S_t,A_t,S_{t+1})\), taking values in \(S\times A\times S\).
Models in \(\mathfrak M_{S,A}\) may differ in their causal structure
and may contain arbitrary latent variables. Each model induces a
well-defined observational distribution over the observed variables,
and interventions on \(A_t\) are interpreted through the truncated
factorization of the corresponding causal model.

For each \(\mathcal G\in\mathfrak M_{S,A}\), let
\(P_{\mathcal G}^{\mathrm{obs}}(s',a\mid s)\) denote its observational
kernel. Given an observational kernel
\(P_{\mathrm{obs}}(s',a\mid s)\), define the compatibility class
\[
\mathfrak M_{S,A}(P_{\mathrm{obs}})
:=
\left\{
\mathcal G\in\mathfrak M_{S,A}:
P_{\mathcal G}^{\mathrm{obs}}(s',a\mid s)
=
P_{\mathrm{obs}}(s',a\mid s)
\ \text{for all }(s,a,s')
\right\}.
\]

We require every model in \(\mathfrak M_{S,A}\) to respect the temporal ordering of the observed variables: \(S_t\) is not a descendant of \(A_t\), and \(A_t\) is not a descendant of \(S_{t+1}\).
\end{definition}
 
In order to avoid ambiguity, throughout the remainder of the paper,
``identifiable from the observational kernel'' means identifiable relative to a
specified class \(\mathfrak M\) of causal graphical models.
 
\begin{definition}[Identifiability of the interventional transition kernel]
\label{def:ident}
Let \(S,A\) be finite and let \(\mathfrak M_{S,A}\) be the model
class of Definition~\ref{def:modelclass}.
The interventional transition kernel is
\emph{identifiable from the observational kernel relative to
\(\mathfrak M_{S,A}\)} if, whenever
\(\mathcal G_1,\mathcal G_2\in\mathfrak M_{S,A}\) satisfy
\[
P_{\mathcal G_1}^{\mathrm{obs}}(s',a\mid s)
=
P_{\mathcal G_2}^{\mathrm{obs}}(s',a\mid s)
\quad\text{for all }(s,a,s'),
\]
it follows that
\[
P_{\mathcal G_1}(s'\mid\doop(a),s)
=
P_{\mathcal G_2}(s'\mid\doop(a),s)
\quad\text{for all }(s,a,s').
\]
\end{definition}
 
Before stating the result we settle a notational point about the finite
examples. The MDP notation of Section~\ref{sec:background} carries a reward
function \(R:S\times A\to\mathbb{R}\) and the discounted value \(V^\pi\). The
examples below use a simpler device, namely a terminal reward
\(r:S\to\mathbb{R}\) received once upon entering the successor state, so that
the quantities we report,
\[
V(\doop(a),s)=\sum_{s'} r(s')\,P(s'\mid \doop(a),s),
\]
are one-step interventional expected rewards rather than discounted
infinite-horizon values. In particular, the absorbing states do not generate a
geometric factor \(1/(1-\gamma)\). The discount factor returns in
Section~\ref{subsec:compounding}, where rewards accumulate across stages.

\subsection{Main Result}
\begin{theorem}[Non-identifiability]
\label{thm:main}
There exist finite state and action spaces \(S,A\), an
observational kernel \(P_{\mathrm{obs}}(s',a\mid s)\), and
two causal graphical models
\[
\mathcal G_1,\mathcal G_2
\in\mathfrak M_{S,A}(P_{\mathrm{obs}})
\]
such that
\[
P_{\mathcal G_1}(s'\mid\doop(a),s)
\neq
P_{\mathcal G_2}(s'\mid\doop(a),s)
\]
for some \((s,a,s')\).
Consequently, the interventional transition kernel is not
identifiable from the observational kernel relative to
\(\mathfrak M_{S,A}\).
\end{theorem}
 
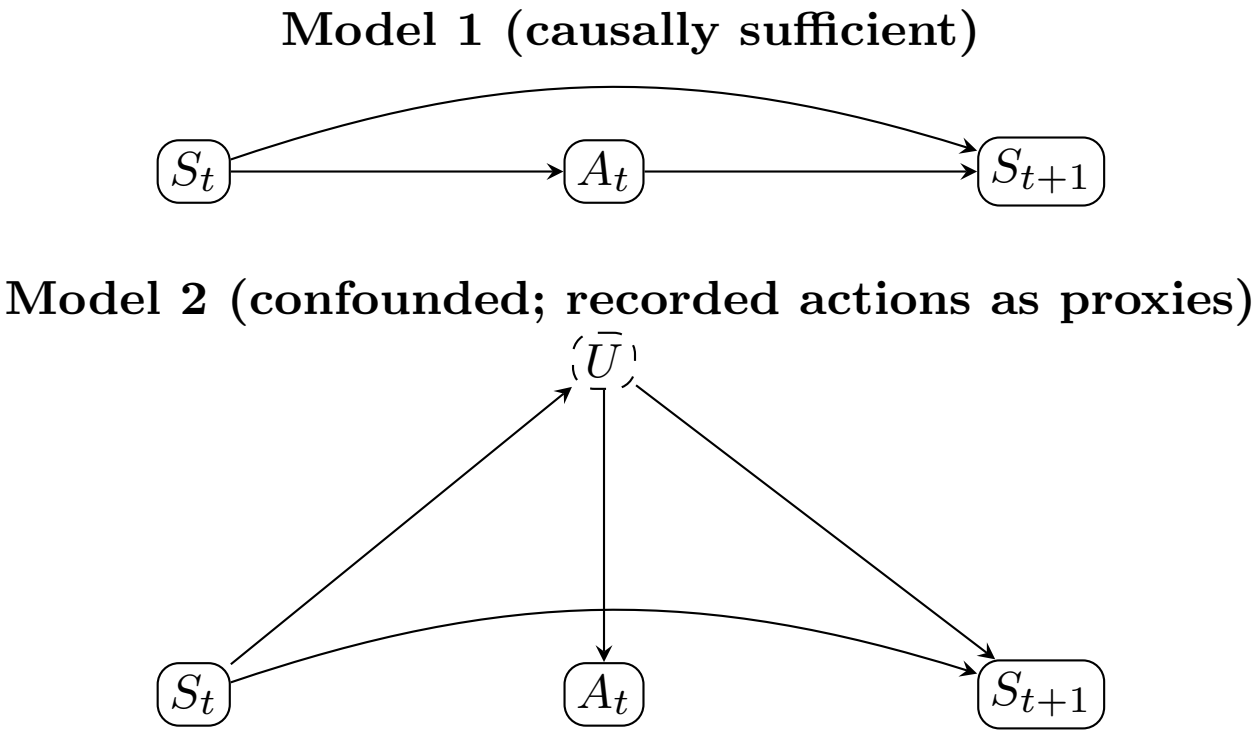
\begin{figure}[t]
\centering
\small
\begin{tabular}{c}
\textbf{Model 1 (causally sufficient)}\\
\begin{tikzpicture}[
  >=stealth,
  node distance=18mm and 22mm,
  obs/.style={draw, rounded corners, inner sep=2.2pt},
  lat/.style={draw, dashed, rounded corners, inner sep=2.2pt},
  lab/.style={font=\small}
]
  \node[obs] (S1) {$S_t$};
  \node[obs, right=of S1] (A1) {$A_t$};
  \node[obs, right=of A1] (Sp1) {$S_{t+1}$};
  \draw[->] (S1) -- (A1);
  \draw[->] (A1) -- (Sp1);
  \draw[->] (S1) to[bend left=18] (Sp1);
\end{tikzpicture}
\\[1.0em]
\textbf{Model 2 (confounded; recorded actions as proxies)}\\
\begin{tikzpicture}[
  >=stealth,
  node distance=18mm and 22mm,
  obs/.style={draw, rounded corners, inner sep=2.2pt},
  lat/.style={draw, dashed, rounded corners, inner sep=2.2pt},
  lab/.style={font=\small}
]
  \node[obs] (S2) {$S_t$};
  \node[obs, right=of S2] (A2) {$A_t$};
  \node[obs, right=of A2] (Sp2) {$S_{t+1}$};
  \node[lat, above=of A2] (U2) {$U$};
  \draw[->] (S2) -- (U2);
  \draw[->] (U2) -- (A2);
  \draw[->] (U2) -- (Sp2);
  \draw[->] (S2) to[bend left=18] (Sp2);
\end{tikzpicture}
\end{tabular}
\caption{Two causal models compatible with the same observed interface
\((S_t,A_t,S_{t+1})\). In Model 1, the action is a direct cause of the next
state. In Model 2, a latent variable \(U\) drives both the recorded action and
the next state, while \(A_t\) has no causal effect on \(S_{t+1}\).}
\label{fig:symmetric-counterexample}
\end{figure}

Theorem~\ref{thm:main} is proved by the explicit finite-state construction
below. Figure~\ref{fig:symmetric-counterexample} shows the two causal
structures used in the proof.

\begin{proof}
Consider
\[
S=\{s_0,s_1,s_2\},
\qquad
A=\{a_1,a_2\},
\]
where \(s_0\) is the only decision state and \(s_1,s_2\) are absorbing. At
\(s_0\), define the observational kernel by
\[
P_{\mathrm{obs}}(a_1\mid s_0)=0.7,
\qquad
P_{\mathrm{obs}}(a_2\mid s_0)=0.3,
\]
and
\[
P_{\mathrm{obs}}(s_1\mid s_0,a_1)=0.8,
\qquad
P_{\mathrm{obs}}(s_1\mid s_0,a_2)=0.3,
\]
with \(P_{\mathrm{obs}}(s_2\mid s_0,a)=1-P_{\mathrm{obs}}(s_1\mid s_0,a)\).
Equivalently,
\[
P_{\mathrm{obs}}(s_1,a_1\mid s_0)=0.56,
\quad
P_{\mathrm{obs}}(s_2,a_1\mid s_0)=0.14,
\]
and
\[
P_{\mathrm{obs}}(s_1,a_2\mid s_0)=0.09,
\quad
P_{\mathrm{obs}}(s_2,a_2\mid s_0)=0.21.
\]
At the absorbing states, fix any logging distribution
\(\beta(\cdot\mid s_i)\) and let
\[
P_{\mathrm{obs}}(s',a\mid s_i)
=
\beta(a\mid s_i)\mathbbm{1}\{s'=s_i\},
\qquad i=1,2.
\]
We now construct the two causal graphical models shown in
Figure~\ref{fig:symmetric-counterexample}.
First, let \(\mathcal G_1\) be the causally sufficient model with arrows
\[
S_t\to A_t,
\qquad
S_t\to S_{t+1},
\qquad
A_t\to S_{t+1}.
\]
At \(s_0\), define
\[
P_{\mathcal G_1}(A_t=a\mid S_t=s_0)
=
P_{\mathrm{obs}}(a\mid s_0),
\]
and
\[
P_{\mathcal G_1}(S_{t+1}=s'\mid S_t=s_0,A_t=a)
=
P_{\mathrm{obs}}(s'\mid s_0,a).
\]
At \(s_1,s_2\), use the absorbing dynamics described above. Then
\[
P_{\mathcal G_1}^{\mathrm{obs}}(s',a\mid s)
=
P_{\mathrm{obs}}(s',a\mid s)
\]
for all \(s,a,s'\). Since \(\mathcal G_1\) has no latent variables, the truncated factorization
removes only the factor for \(A_t\) and leaves the factor for \(S_{t+1}\)
untouched, so intervention on \(A_t\) gives
\[
P_{\mathcal G_1}(s'\mid \doop(a),s_0)
=
P_{\mathrm{obs}}(s'\mid s_0,a).
\]
In particular,
\[
P_{\mathcal G_1}(s_1\mid \doop(a_1),s_0)=0.8,
\qquad
P_{\mathcal G_1}(s_1\mid \doop(a_2),s_0)=0.3.
\]
Second, let \(\mathcal G_2\) contain a latent variable
\(U\in\{u_1,u_2\}\), with arrows
\[
S_t\to U,
\qquad
U\to A_t,
\qquad
U\to S_{t+1},
\qquad
S_t\to S_{t+1},
\]
and no arrow \(A_t\to S_{t+1}\). At \(s_0\), set
\[
P_{\mathcal G_2}(U=u_1\mid S_t=s_0)=0.7,
\qquad
P_{\mathcal G_2}(U=u_2\mid S_t=s_0)=0.3,
\]
and let the recorded action variable be the deterministic proxy
\[
a(u_1)=a_1,
\qquad
a(u_2)=a_2,
\]
so that
\[
P_{\mathcal G_2}(A_t=a\mid U=u)=\mathbbm{1}\{a=a(u)\}.
\]
Finally, define
\[
P_{\mathcal G_2}(S_{t+1}=s'\mid S_t=s_0,U=u)
=
P_{\mathrm{obs}}(s'\mid s_0,a(u)).
\]
Then, marginalizing over \(U\),
\[
\begin{aligned}
P_{\mathcal G_2}^{\mathrm{obs}}(s',a\mid s_0)
&=
\sum_u
P_{\mathcal G_2}(s'\mid s_0,u)
P_{\mathcal G_2}(a\mid u)
P_{\mathcal G_2}(u\mid s_0)  \\
&=
P_{\mathrm{obs}}(s',a\mid s_0).
\end{aligned}
\]
At the absorbing states \(s_i\), \(i=1,2\), choose
\[
P_{\mathcal G_2}(U=u_1\mid S_t=s_i)=\beta(a_1\mid s_i),
\qquad
P_{\mathcal G_2}(U=u_2\mid S_t=s_i)=\beta(a_2\mid s_i),
\]
keep the deterministic proxy map \(a(u_1)=a_1\), \(a(u_2)=a_2\), and set
\[
P_{\mathcal G_2}(S_{t+1}=s_i\mid S_t=s_i,U=u)=1
\]
for all \(u\). Hence, at \(s_1\) and \(s_2\),
\[
P_{\mathcal G_2}^{\mathrm{obs}}(s',a\mid s_i)
=
\beta(a\mid s_i)\mathbbm{1}\{s'=s_i\},
\]
just as in \(\mathcal G_1\). Therefore
\(\mathcal G_2\in \mathfrak M_{S,A}(P_{\mathrm{obs}})\).

However, in \(\mathcal G_2\), intervening on \(A_t\) only replaces the
mechanism \(U\to A_t\). Since there is no arrow \(A_t\to S_{t+1}\), the
intervention does not affect \(S_{t+1}\):
\[
\begin{aligned}
P_{\mathcal G_2}(s'\mid \doop(a),s_0)
&=
\sum_u
P_{\mathcal G_2}(s'\mid s_0,u)
P_{\mathcal G_2}(u\mid s_0)  \\
&=
P_{\mathcal G_2}(s'\mid s_0),
\end{aligned}
\]
which is independent of \(a\). In particular,
\[
P_{\mathcal G_2}(s_1\mid \doop(a_1),s_0)
=
P_{\mathcal G_2}(s_1\mid \doop(a_2),s_0)
=
0.8\cdot 0.7+0.3\cdot 0.3
=
0.65.
\]
Thus \(\mathcal G_1\) and \(\mathcal G_2\) induce the same observational kernel,
but
\[
P_{\mathcal G_1}(s_1\mid \doop(a_1),s_0)=0.8
\neq
0.65
=
P_{\mathcal G_2}(s_1\mid \doop(a_1),s_0).
\]
Therefore \(P(s'\mid \doop(a),s)\) is not identifiable from
\(P_{\mathrm{obs}}(s',a\mid s)\) relative to \(\mathfrak M_{S,A}\).
\end{proof}
 
Two features of the construction are worth making explicit. The behavior policy
\(\beta(a\mid s)\) admits two distinct mechanistic readings: in
\(\mathcal G_1\) it is generated by the mechanism \(S_t\to A_t\), and in
\(\mathcal G_2\) by the latent path \(S_t\to U\to A_t\). The two mechanisms
induce the same logged action distribution while carrying different causal
interpretations, and we return to this in Section~\ref{sec:discussion}, where we
ask what it takes in order to know a behavior policy. Also, the construction
shows that causal sufficiency, understood as the absence of unobserved common
causes of \(A_t\) and \(S_{t+1}\) after conditioning on \(S_t\), is not testable
from \(P_{\mathrm{obs}}(s',a\mid s)\) alone. In \(\mathcal G_1\) we have
\(P(s'\mid \doop(a),s)=P(s'\mid s,a)\), whereas in \(\mathcal G_2\) this
equality fails, and yet the observational kernel is the same in both.

\subsection{Corollaries}
\begin{corollary}[Non-identifiability of the decision problem]
\label{cor:decision}
Fix the reward \(r(s_1)=1\), \(r(s_2)=0\), and define the interventional value
of an action at \(s_0\) by
\[
V(\doop(a),s_0)=\sum_{s'} r(s')\,P(s'\mid \doop(a),s_0),
\]
and the action gap by
\[
\Delta(s_0)=\max_a V(\doop(a),s_0)-\min_a V(\doop(a),s_0).
\]
Then \(\Delta(s_0)\) is not identifiable from
\(P_{\mathrm{obs}}(s',a\mid s_0)\). In \(\mathcal G_1\),
\(\Delta(s_0)=0.5\), whereas in \(\mathcal G_2\), \(\Delta(s_0)=0\) and every
policy attains value \(0.65\) at \(s_0\). Consequently, the optimal policy, the
optimal value, and the existence of a non-degenerate decision problem at
\(s_0\) are not determined by the offline kernel.
\end{corollary}
\begin{proof}
Both values follow from the interventional laws computed in the proof of
Theorem~\ref{thm:main}. In \(\mathcal G_1\),
\[
V(\doop(a_1),s_0)=0.8,
\qquad
V(\doop(a_2),s_0)=0.3.
\]
In \(\mathcal G_2\),
\[
V(\doop(a_1),s_0)=V(\doop(a_2),s_0)=0.65.
\]
Thus, for any policy \(\pi\), the value at \(s_0\) is
\[
\sum_a \pi(a\mid s_0)\cdot 0.65=0.65.
\]
The two models coincide observationally by Theorem~\ref{thm:main}, but the
action gaps differ. Hence the gap is not identifiable.
\end{proof}

\begin{corollary}[The inert reading is compatible with every log]
\label{cor:universal}
Let \(P_{\mathrm{obs}}(s',a\mid s)\) be an arbitrary observational kernel over finite \(S,A\), and let \(\mathfrak M_{S,A}\) be the class of Definition~\ref{def:modelclass}. Then \(\mathfrak M_{S,A}(P_{\mathrm{obs}})\) contains a model \(\mathcal G_0\) in which the action has no effect:
\[
P_{\mathcal G_0}(s'\mid \doop(a),s)
=P_{\mathrm{obs}}(s'\mid s)
:=\sum_{a'}P_{\mathrm{obs}}(s',a'\mid s)
\qquad\text{for every }a\in A.
\]
Consequently: (i) whenever there exist a state \(s\), two actions \(a,b\) with
\(P_{\mathrm{obs}}(a\mid s)>0\) and \(P_{\mathrm{obs}}(b\mid s)>0\), and a
successor state \(s'\) such that \(P_{\mathrm{obs}}(s'\mid s,a)\neq P_{\mathrm{obs}}(s'\mid s,b)\), the interventional kernel is not identifiable relative to \(\mathfrak M_{S,A}\),
so the non-identifiability of Theorem~\ref{thm:main} is not a feature of
the particular kernel exhibited there, but of every kernel whose
conditionals distinguish two logged actions; and (ii) for every reward
\(r:S\to\mathbb{R}\) and every state \(s\), the hypothesis that the action gap
vanishes, \(\Delta(s)=\max_a V(\doop(a),s)-\min_a V(\doop(a),s)=0\), is
compatible with \(P_{\mathrm{obs}}\): no offline log, of any size, can refute
the claim that the agent's available actions are causally equivalent options.
\end{corollary}
\begin{proof}
The construction of \(\mathcal G_2\) in Theorem~\ref{thm:main} is generic. Let
\(U\) take values in \(A\), with
\(P_{\mathcal G_0}(U=a\mid S_t=s)=P_{\mathrm{obs}}(a\mid s)\), let the recorded
action be the identity proxy \(A_t=U\), and set
\(P_{\mathcal G_0}(S_{t+1}=s'\mid S_t=s,U=a)=P_{\mathrm{obs}}(s'\mid s,a)\)
(arbitrary where \(P_{\mathrm{obs}}(a\mid s)=0\)), with no edge
\(A_t\to S_{t+1}\). Marginalizing over \(U\) returns
\(P_{\mathrm{obs}}(s',a\mid s)\), so \(\mathcal G_0\in\mathfrak M_{S,A}(P_{\mathrm{obs}})\). Intervening on \(A_t\)
deletes the only mechanism in which \(A_t\) participates, and since \(A_t\) is
not a parent of \(S_{t+1}\),
\[
P_{\mathcal G_0}(s'\mid\doop(a),s)
=\sum_{a'}P_{\mathrm{obs}}(a'\mid s)\,P_{\mathrm{obs}}(s'\mid s,a')
=P_{\mathrm{obs}}(s'\mid s),
\]
independent of \(a\). For (i), consider the causally sufficient model that reads the logged
conditionals as mechanisms, as \(\mathcal G_1\) does in
Theorem~\ref{thm:main}, with an arbitrary kernel for actions of zero
logging probability at \(s\). It lies in
\(\mathfrak M_{S,A}(P_{\mathrm{obs}})\) and yields
\(P(s'\mid\doop(c),s)=P_{\mathrm{obs}}(s'\mid s,c)\) for every action
\(c\) with \(P_{\mathrm{obs}}(c\mid s)>0\). Since
\(P_{\mathrm{obs}}(s'\mid s,a)\neq P_{\mathrm{obs}}(s'\mid s,b)\), these
two values cannot both equal the common value
\(P_{\mathrm{obs}}(s'\mid s)\) that \(\mathcal G_0\) assigns to every
action, so the two models disagree under intervention at \((s,s')\).

Claim
(ii) is immediate, since in \(\mathcal G_0\) all actions share a single
interventional law.
\end{proof}

\begin{corollary}[Neither difference nor equivalence is identified]
\label{cor:equivalence}
Let \(|S|\ge 2\) and \(|A|\ge 2\), let \(P_{\mathrm{obs}}(s',a\mid s)\) be an
arbitrary observational kernel, and let \(r:S\to\mathbb{R}\) be a reward
normalized so that \(\min_{s'}r(s')=0\) and \(\max_{s'}r(s')=1\). For every
state \(s\) and every pair of distinct actions \(a,b\in A\), the class
\(\mathfrak M_{S,A}(P_{\mathrm{obs}})\) contains models \(\mathcal G^+\)
and \(\mathcal G^-\) such that
\[
\bigl[V^{+}(a)-V^{+}(b)\bigr]-\bigl[V^{-}(a)-V^{-}(b)\bigr]
=2-\beta(a\mid s)-\beta(b\mid s)\;\ge\;1,
\]
where \(V^{\pm}(c)=\sum_{s'}r(s')\,P_{\mathcal G^{\pm}}(s'\mid\doop(c),s)\).
Consequently, at least one of the two models assigns different
interventional laws to \(a\) and \(b\), and at least one of them satisfies
\(|V^{\pm}(a)-V^{\pm}(b)|\ge 1/2\). Together with
Corollary~\ref{cor:universal}, it follows that the observational kernel
establishes neither that \(a\) and \(b\) differ in their causal
consequences, nor that one of them is strictly better, nor that they are
causally equivalent, nor even that they are approximately equivalent to
within any \(\varepsilon<1/2\).
\end{corollary}
\begin{proof}
Fix \(s\) and \(a\neq b\), and choose states \(s^{*}\) and \(s_{*}\) with
\(r(s^{*})=1\) and \(r(s_{*})=0\); they are distinct because \(r\) is not
constant. Let the latent variable \(U\) take values in \(A\times S^{A}\):
its first coordinate is the logged action, and its second records, for
each action \(c\), the successor state that \(c\) would produce. The graph
has arrows \(S_t\to U\), \(U\to A_t\), \(U\to S_{t+1}\), \(A_t\to S_{t+1}\),
the logged action is the first coordinate of \(U\), and \(S_{t+1}\) is the
coordinate of the second component indexed by \(A_t\). This graph respects
the temporal ordering of Definition~\ref{def:modelclass}.

In \(\mathcal G^+\), draw the first coordinate \(c\) with probability
\(\beta(c\mid s)\) and its own successor coordinate from
\(P_{\mathrm{obs}}(\cdot\mid s,c)\); when \(c\neq a\), set the coordinate
for \(a\) to \(s^{*}\); when \(c\neq b\), set the coordinate for \(b\) to
\(s_{*}\); fill the remaining coordinates arbitrarily. Only the coordinate
of the logged action is ever revealed, so the observed kernel at \(s\) is
\(P_{\mathrm{obs}}(\cdot,\cdot\mid s)\); at other states use any model of
the class, for instance that of Corollary~\ref{cor:universal}. Hence
\(\mathcal G^+\in\mathfrak M_{S,A}(P_{\mathrm{obs}})\). Intervening on
\(A_t\) selects the corresponding coordinate for every unit, so
\[
V^{+}(a)=\sum_{s'}r(s')P_{\mathrm{obs}}(s',a\mid s)+1-\beta(a\mid s),
\qquad
V^{+}(b)=\sum_{s'}r(s')P_{\mathrm{obs}}(s',b\mid s).
\]
Model \(\mathcal G^-\) exchanges the roles of \(s^{*}\) and \(s_{*}\): it
sets the coordinate for \(a\) to \(s_{*}\) when \(c\neq a\) and the
coordinate for \(b\) to \(s^{*}\) when \(c\neq b\), which gives
\(V^{-}(a)=\sum_{s'}r(s')P_{\mathrm{obs}}(s',a\mid s)\) and
\(V^{-}(b)=\sum_{s'}r(s')P_{\mathrm{obs}}(s',b\mid s)+1-\beta(b\mid s)\).
Subtracting yields the displayed identity, and the inequality holds because
\(\beta(a\mid s)+\beta(b\mid s)\le 1\). Two numbers whose difference is at
least \(1\) cannot both vanish, and at least one of them has absolute value
at least \(1/2\). Distinct interventional values imply distinct
interventional laws.
\end{proof}

\begin{remark}[Partial identification does not restore the decision problem]
\label{rem:bounds}
The log is not entirely silent about interventions. In every model of
\(\mathfrak M_{S,A}(P_{\mathrm{obs}})\) respecting the temporal ordering, so that \(S_t\) is not a descendant of \(A_t\), nor \(A_t\) a descendant of \(S_{t+1}\), the truncated factorization yields
the assumption-free bounds
\[
P_{\mathrm{obs}}(s',a\mid s)
\;\le\;
P(s'\mid\doop(a),s)
\;\le\;
P_{\mathrm{obs}}(s',a\mid s)+1-P_{\mathrm{obs}}(a\mid s),
\]
familiar from \citet{robins1989bounds} and \citet{manski1990bounds}: deleting
the factor that generates \(A_t\) can only raise the probability mass at
\((s',a)\), and by at most the mass that the log placed on the other actions.
The intervals for different actions, however, always overlap. Each of
them contains the common value \(P_{\mathrm{obs}}(s'\mid s)=\sum_{a'}P_{\mathrm{obs}}(s',a'\mid s)\), since the lower bound is one of the terms of this sum and the remaining
terms add up to at most \(1-P_{\mathrm{obs}}(a\mid s)\). This common value
is exactly the interventional law of the inert model of Corollary~\ref{cor:universal}. Consequently, the bounds may limit how large the difference between two actions could be, but they never establish that the actions differ, nor that one of them is strictly
better than another, and therefore they do not supply causal warrant in
the sense of condition~(W). Corollary~\ref{cor:equivalence} shows that the same holds for any quantitative relaxation of~(W). For two actions \(a,b\) and a reward normalized so that \(\min_{s'}r(s')=0\) and \(\max_{s'}r(s')=1\), the bounds on \(V(\doop(a),s)-V(\doop(b),s)\) form an interval of width \(2-\beta(a\mid s)-\beta(b\mid s)\ge 1\) that
contains \(0\). Its endpoints are attained by models in the compatibility
class: for the upper endpoint, take the model in which every unit not
logged with \(a\) would reach a state of maximal reward under \(a\), and
every unit not logged with \(b\) a state of minimal reward under \(b\).
Hence the log is always compatible with a difference of at least \(1/2\)
in absolute value, and it cannot establish even that the two actions are
approximately equivalent.

Corollary~\ref{cor:universal} states the same limitation at the level of models: the compatibility class always contains a model in which all actions are causally
equivalent. Consequently, no strict causal preference between
actions, and no claim that the action gap is positive, can be
established from the observational kernel alone.
\end{remark}

\begin{corollary}[Association vs.\ intervention in the offline MDP interface]
\label{cor:hierarchy}
Let $P_{\mathrm{obs}}(s',a\mid s)$ be the large-sample kernel induced by an offline dataset $\mathcal D_\beta$. Without additional structural information or identification assumptions beyond compatibility with $P_{\mathrm{obs}}$, the interventional dynamics $P(s'\mid \doop(a),s)$ are not identifiable from
$P_{\mathrm{obs}}(s',a\mid s)$ alone. In the terms of Section~\ref{subsec:hierarchy}, the offline interface supports Level~1 (associational) information in Pearl's hierarchy, while a Level~2 (interventional) semantics for $P_{\mathrm{obs}}(s'\mid s,a)$ requires further assumptions (e.g., versions of causal sufficiency or sequential ignorability).
\end{corollary}
\begin{corollary}[Extra information is needed for CDT under causal uncertainty]
\label{cor:cdt}
Consider the criterion~\eqref{eq:cdt-unknown} present in \citet{GonzalezSoto2026Choosing}, and take as the family of candidate models a finite subfamily \(\mathcal M\subseteq\mathfrak M_{S,A}(P_{\mathrm{obs}})\), with \(\mathfrak M\) as in
Theorem~\ref{thm:main}. Each candidate \(m\) fixes its own interventional terms \(P_m(\cdot\mid \doop(a))\), so the inner expectations in~\eqref{eq:cdt-unknown} are well defined. However, by Theorem~\ref{thm:main} and Corollary~\ref{cor:universal}, whenever \(P_{\mathrm{obs}}(s'\mid s,a)\) depends on \(a\) the subfamily can be chosen to contain models whose interventional terms differ, for instance the causally sufficient reading and the inert model \(\mathcal G_0\). The value that~\eqref{eq:cdt-unknown} assigns to an action therefore depends on how the weights \(P_{\mathcal M}\) are distributed among these models. Since
every model in the class induces the same kernel, \(P_{\mathrm{obs}}\) provides no evidence that favors one of them over another. Hence an offline agent restricted to the canonical interface cannot obtain from \(P_{\mathrm{obs}}\)
alone the weighting that the criterion requires. It must either shrink the class by means of additional causal structure or identification assumptions, such as restrictions on admissible graphs, causal sufficiency, sequential ignorability,
or domain-specific invariances, or else import the weighting through a prior which the log does not revise (Section~\ref{subsec:agent-spectator}).
\end{corollary}

\subsection{A Sequential Construction}
\label{subsec:sequential}
The construction of Theorem~\ref{thm:main} is deliberately one-step, which makes the non-identifiability easy to see but also locates it in what is, formally, a contextual bandit. One might suspect that the phenomenon is an artifact of the single decision and dissolves once genuine temporal structure is present. We will show that this is not the case. We exhibit a two-step environment in which the latent confounder is itself affected by the agent's first action, placing the problem in the treatment-confounder feedback configuration studied in longitudinal causal inference. The obstruction is the same as in the one-step case, namely that the relevant
confounder is not observed, and at the end of this section we explain why the
$g$-formula does not help once the confounder is latent. What the temporal structure genuinely adds is that the discrepancy between the two readings accumulates as the agent plans further ahead, without bound in the undiscounted case, which is the subject of Section~\ref{subsec:compounding}. Our aim, in exhibiting all of this, is to show that the agency verdict of Section~\ref{sec:discussion} remains valid once the agent plans over time, and that the advantage which the agent may be wrongly crediting to its own control grows with the planning horizon.
 
\emph{Environment.} Let the states $S_0$, $S_1$, $S_2$ take values in
$\{x_0\}$, $\{x_L,x_R\}$ and $\{g,b\}$, respectively, and let both actions
$A_0$, $A_1$ take values in $\{a_1,a_2\}$, with reward $r(g)=1$, $r(b)=0$
collected at the final state $S_2$. The first action routes deterministically and
identically in both models, $a_1\mapsto x_L$ and $a_2\mapsto x_R$, and
the logging distribution at $x_0$ is arbitrary with full support. Writing
$\ell(a_1)=L$ and $\ell(a_2)=R$ for the branch reached by $a$, both
models reproduce the second-stage observational kernel
\[
\begin{aligned}
&P_{\mathrm{obs}}(a_1\mid x_L)=0.7, &&P_{\mathrm{obs}}(g\mid x_L,a_1)=0.8,
&&P_{\mathrm{obs}}(g\mid x_L,a_2)=0.3,\\
&P_{\mathrm{obs}}(a_1\mid x_R)=0.6, &&P_{\mathrm{obs}}(g\mid x_R,a_1)=0.6,
&&P_{\mathrm{obs}}(g\mid x_R,a_2)=0.1.
\end{aligned}
\]
\emph{Causally sufficient model $\mathcal H_1$.} Here the second action is
a genuine cause: within each branch the structure is $S_1\to A_1$,
$S_1\to S_2$, $A_1\to S_2$, with $A_0\to S_1$ the routing edge. The
interventional second-stage law coincides with the conditional,
\[
P_{\mathcal H_1}\bigl(g\mid x_\ell,\doop(A_1=a)\bigr)
=P_{\mathrm{obs}}(g\mid x_\ell,a),
\qquad \ell\in\{L,R\},
\]
so the second-stage action gap is $0.8-0.3=0.5$ at $x_L$ and
$0.6-0.1=0.5$ at $x_R$.
\emph{Confounded model $\mathcal H_2$.} Within each branch we reproduce
the device of Theorem~\ref{thm:main}: a latent $U_1\in\{u_1,u_2\}$ with
$P_{\mathcal H_2}(U_1=u_1\mid x_\ell)=P_{\mathrm{obs}}(a_1\mid x_\ell)$,
the second action a deterministic proxy $A_1=a(U_1)$ with $a(u_1)=a_1$
and $a(u_2)=a_2$, the outcome law
$P_{\mathcal H_2}(g\mid x_\ell,U_1=u)=P_{\mathrm{obs}}(g\mid x_\ell,a(u))$,
and no edge $A_1\to S_2$. The branch structure is $A_0\to S_1$,
$S_1\to U_1$, $U_1\to A_1$, $U_1\to S_2$, $S_1\to S_2$. Fixing the second
action is then inert:
\[
P_{\mathcal H_2}\bigl(g\mid x_\ell,\doop(A_1=a)\bigr)
=\sum_u P_{\mathrm{obs}}(g\mid x_\ell,a(u))\,
P_{\mathcal H_2}(U_1=u\mid x_\ell),
\]
independent of $a$. Numerically,
\[
P_{\mathcal H_2}\bigl(g\mid x_L,\doop(A_1=a)\bigr)=0.8\cdot0.7+0.3\cdot0.3=0.65,
\]
\[
P_{\mathcal H_2}\bigl(g\mid x_R,\doop(A_1=a)\bigr)=0.6\cdot0.6+0.1\cdot0.4=0.40,
\]
so the second-stage action gap is $0$ in both branches.
\emph{Observational equivalence.} The two models share $S_0$, the logging
law at $x_0$, the deterministic routing $P(S_1\mid x_0,A_0)$, the
second-stage action law $P(A_1\mid S_1)$, and, because the proxy is
deterministic so that $A_1$ reveals $U_1$, the outcome conditional
$P(S_2\mid S_1,A_1)=P_{\mathrm{obs}}(S_2\mid S_1,A_1)$. They therefore
induce the same distribution over the entire trajectory
$(S_0,A_0,S_1,A_1,S_2)$.
\begin{proposition}[Non-identifiability of the multi-step interventional value]
\label{prop:sequential}
For the two-step environment above there exist a causally sufficient
model $\mathcal H_1$ and a confounded model $\mathcal H_2$ that induce the
same observational distribution over $(S_0,A_0,S_1,A_1,S_2)$, yet differ
on the two-step interventional value
\[
V(a,b):=P\bigl(S_2=g\mid \doop(A_0=a),\doop(A_1=b)\bigr).
\]
The immediate interventional effect $P(S_1\mid \doop(A_0=a))$ is the
same in both models, whereas the second-stage action gap
\[
\Delta_1(a):=\max_{b}V(a,b)-\min_{b}V(a,b)
\]
satisfies $\Delta_1(a)=0.5$ in $\mathcal H_1$ and $\Delta_1(a)=0$ in
$\mathcal H_2$, for each $a\in\{a_1,a_2\}$. Hence the contribution of the second,
sequential action to the interventional value is not identifiable from
the offline trajectory distribution.
\end{proposition}
\begin{proof}
Observational equivalence was established above, and the immediate effect
is the deterministic routing, common to both models. The values follow
from the second-stage interventional laws: in $\mathcal H_1$,
$V(a,b)=P_{\mathrm{obs}}(g\mid x_{\ell(a)},b)$, giving
$\Delta_1(a)=0.5$; in $\mathcal H_2$,
$V(a,b)=P_{\mathcal H_2}(g\mid x_{\ell(a)})$ is independent of $b$, giving
$\Delta_1(a)=0$.
\end{proof}

The obstruction in \(\mathcal H_2\) takes a sequential form. At the second
decision the action \(A_1\) is a deterministic function of \(U_1\), which also
governs \(S_2\), and \(U_1\) is absent from the observed history
\((S_0,A_0,S_1)\); sequential ignorability, the requirement that \(A_1\) be
independent of the potential outcomes given that history, therefore fails.
Moreover \(U_1\) depends on \(S_1\), which is itself determined by \(A_0\), so
intervening on the first action changes the law of \(U_1\), and the confounder
occupies the position of a time-varying confounder affected by prior treatment.

This is the treatment-confounder feedback configuration, in which
conventional adjustment, by stratification or regression over the
marginal distribution of the time-varying covariates, fails for the joint
effect of \((A_0,A_1)\), since those covariates are themselves affected by
\(A_0\). Had the confounder been measured, and had the logging mechanism
satisfied conditional positivity, the joint effect could be identified by
longitudinal adjustment through the \(g\)-formula, under consistency and
sequential exchangeability \citep{robins1986new,hernan2020causal}. The
deterministic proxy used in \(\mathcal H_2\) does not satisfy conditional
positivity, since \(P(A_1=a_2\mid U_1=u_1)=0\), but the non-identifiability
does not depend on this determinism: the stochastic proxies of
Section~\ref{subsec:proxy} can be substituted in each branch. The
difficulty here comes from the unobservability of \(U_1\): the
\(g\)-formula is unavailable, and by Proposition~\ref{prop:sequential} no
functional of the observed longitudinal distribution recovers the effect.

\subsection{Compounding over the Horizon}
\label{subsec:compounding}
The obstruction chains across stages. Consider \(H\) stages, identifying the successor states \(g\) and \(b\) of each stage with the two decision states \(x_L\) and \(x_R\) of the next. One adjustment to the numbers of
Section~\ref{subsec:sequential} keeps the accounting exact: we give both
decision states the same action-conditional outcome law,
\[
P_{\mathrm{obs}}(g\mid x,a_1)=0.8,
\qquad
P_{\mathrm{obs}}(g\mid x,a_2)=0.3,
\qquad x\in\{x_L,x_R\},
\]
while the logged action distributions \(\beta(\cdot\mid x_L)\) and
\(\beta(\cdot\mid x_R)\) remain arbitrary with full support. The reason for the adjustment is worth recording. With the kernels of
Section~\ref{subsec:sequential} the two decision states have different
continuation values, so the believed advantage of one policy over another
mixes two sources: the per-stage reward gap between actions, and the value of steering the chain toward the better state. Equalizing the outcome laws makes the two decision states exchangeable, removes the steering term, and lets the believed advantage be computed in closed form. The separation between the two readings persists under the original kernels as well; numerically it is larger there. For example, with \(H=2\), \(\gamma=1\),
and initial state \(x_L\), the best policy in the effective reading, which
always selects \(a_1\), attains \(1.56\), and the worst, which always
selects \(a_2\), attains \(0.46\), so the believed advantage is \(1.10\),
rather than the \(1.0\) obtained under the equalized kernels. Its exact
size, however, then depends on the initial state and on the state
distribution that each policy induces.

Every stage reproduces the device of Theorem~\ref{thm:main} and admits both an effective (\(\mathcal H_1\)-type) and an inert (\(\mathcal H_2\)-type) reading of the same observational kernel. Since each \(U_t\) has \(S_t\) as its only parent, no latent variable is shared across stages, and the trajectory distribution factorizes as \(\prod_t P(s_{t+1},a_t\mid s_t)\) under both readings; matching the factors stage by stage, exactly as in the proof of Theorem~\ref{thm:main}, therefore matches the whole. Unlike the one-step examples, where the terminal reward is received once, the \(H\)-stage chain awards the successor-state reward \(r\) at every transition and accumulates it with discount, as in the return \(V^\pi\) of Section~\ref{sec:background}, with \(r(S_{t+1})\) in place of \(R(S_t,A_t)\). This is what reintroduces the discount factor \(\gamma\) that the one-step examples did not require. Because the horizon is finite, we also allow the undiscounted case \(\gamma=1\), which the infinite-horizon definition of Section~\ref{sec:background} excluded.

In the effective reading, the expected reward collected at a stage depends only on the action taken there: \(0.8\) under \(a_1\) and \(0.3\) under \(a_2\), from either decision state. Hence, from any initial state, the policy that always plays \(a_1\) attains \(\sum_{t=0}^{H-1}\gamma^{t}\,0.8\), the policy that always plays \(a_2\) attains \(\sum_{t=0}^{H-1}\gamma^{t}\,0.3\), and every policy lies between the two, so the believed advantage of the best over the worst policy is exactly
\[
\sum_{t=0}^{H-1}\gamma^{t}\,0.5
=
0.5\,\frac{1-\gamma^{H}}{1-\gamma},
\]
independent of the trajectory distribution. In the inert reading the
transition law under intervention does not depend on the action, so every
policy attains the same value and the genuine interventional advantage is
exactly \(0\) throughout. Undiscounted over a finite horizon the believed
advantage is \(0.5H\), growing without bound as \(H\to\infty\); under
discounting it is bounded by \(0.5/(1-\gamma)\). The single-decision gap of Corollary~\ref{cor:decision}, fixed at \(0.5\),
thus accumulates with the planning horizon: the more the agent plans, the larger
the advantage it ascribes to its own control, an advantage which is illusory if
the environment is of the inert type.
 
\subsection{The Markov Property Does Not Exclude the Confounded Model}
\label{subsec:markov}
One might object that \(\mathcal G_2\) fails to be a legitimate MDP: it carries a latent \(U\) that influences \(S_{t+1}\), whereas the state of an MDP is meant to screen the future off from everything else. The objection conflates two readings of the transition kernel.
 
On the \emph{observational} reading, an MDP asks only that the observed process be Markov, that is, that \(P_{\mathrm{obs}}(s'\mid s,a)\) be a well-defined kernel satisfying \(S_{t+1}\perp(S_{<t},A_{<t})\mid(S_t,A_t)\). Model
\(\mathcal G_2\) meets this requirement. In the one-step construction the
condition is vacuous, as there is no earlier history; every model over
\((S_t,A_t,S_{t+1})\), confounded or not, induces a well-defined one-step
kernel, so \(\mathcal G_2\) cannot be ruled out on Markov grounds. The
substantive check is the sequential model \(\mathcal H_2\) of
Section~\ref{subsec:sequential}. There \((S_0,A_0)\) reach the second stage only through \(S_1\), and the confounder \(U_1\) has \(S_1\) as its only parent, so \(S_2\perp(S_0,A_0)\mid S_1\). Conditioning in addition on \(A_1\) does not disturb this. The only paths between \(A_0\) and \(S_2\) are \(A_0\to S_1\to S_2\) and \(A_0\to S_1\to U_1\to S_2\), and neither of them contains a collider, so conditioning on further variables cannot open one; hence \(S_2\perp(S_0,A_0)\mid(S_1,A_1)\) as well. The behavior policy
\(\beta(a\mid s)=P_{\mathrm{obs}}(a\mid s)\) is a legitimate state-dependent policy too, notwithstanding that it is implemented through the latent path \(S_t\to U\to A_t\). What an observer records is therefore exactly the trajectory distribution of a bona fide MDP run under a Markov policy.
 
Markovianity constrains the observational conditional-independence structure; it does not certify the equality
\(P_{\mathrm{obs}}(s'\mid s,a)=P(s'\mid\doop(a),s)\). In \(\mathcal G_2\) the observational conditional depends on \(a\) because \(A_t\) carries information about \(U\) along the path \(A_t\leftarrow U\to S_{t+1}\). The intervention \(\doop(A_t=a)\) severs that path, \(A_t\) becomes uninformative about \(U\), and the outcome law reverts to its \(U\)-marginal. This is the source of the divergence between the two kernels.
 
On the \emph{causal} reading, an MDP stipulates that \(P(s'\mid s,a)\) is itself the generative mechanism, with \(A_t\) exogenous and no latent common cause of \(A_t\) and \(S_{t+1}\) once \(S_t\) is fixed. This reading does exclude \(\mathcal G_2\), but it does so by building in causal sufficiency, which is the very assumption in question and which, as we noted after the proof of Theorem~\ref{thm:main}, is not testable from \(P_{\mathrm{obs}}\). Augmenting the state to \(\tilde S_t=(S_t,U)\) restores causal sufficiency, and with it the interventional reading of the kernel yet it presupposes access to \(U\), which the interface withholds; and the log does not reveal whether the augmentation is even necessary. The appeal to the Markov property thus relocates the causal assumption into the choice of state variable rather than supplying it from the data.
 
\subsection{The Proxy Need Not Be Deterministic}
\label{subsec:proxy}

In \(\mathcal G_2\) the map \(u\mapsto a(u)\) is a bijection, so within the log the recorded action reveals \(U\) exactly. One may object that \(U\) is then not genuinely latent and that the construction is degenerate. There are two replies.
 
What \(A_t\) reveals about \(U\) is relative to the regime. The correspondence is carried by the mechanism \(U\to A_t\), and that is exactly the mechanism which \(\doop(A_t=a)\) deletes. Once the action is set from outside it carries no information about \(U\), which is why the observational and interventional kernels separate. Recovering \(U\) from \(A_t\) is therefore possible only in the regime in which the agent is not acting. Nor does enlarging the state with the recorded action, \((S_t,A_t)\), supply an adjustment covariate: under intervention the second coordinate records the agent's own choice rather than the latent cause.
 
Determinism is also not load-bearing. Retain the graph of \(\mathcal G_2\) and let the proxy be stochastic, with \(P(U=u_1\mid s_0)=p\),
\(P(A_t=a_1\mid U=u_k)=q_k\) and \(P(S_{t+1}=s_1\mid s_0,U=u_k)=r_k\). Write
\[
w_{11}=p q_1,\quad w_{21}=(1-p)q_2,\quad
w_{12}=p(1-q_1),\quad w_{22}=(1-p)(1-q_2)
\]
for the joint masses \(w_{kj}=P(U=u_k,A_t=a_j\mid s_0)\). Compatibility with
\(P_{\mathrm{obs}}\) amounts to
\[
w_{11}+w_{21}=0.7,\qquad w_{12}+w_{22}=0.3,\qquad
w_{11}r_1+w_{21}r_2=0.56,\qquad w_{12}r_1+w_{22}r_2=0.09.
\]
These are three independent constraints on five parameters, since the
second equation follows from the first. They therefore admit many
solutions, including solutions in which every action has positive
probability given each latent state. For every solution, since there is
no arrow \(A_t\to S_{t+1}\),
\[
\begin{aligned}
P(s_1\mid \doop(a),s_0)
&=(w_{11}+w_{12})r_1+(w_{21}+w_{22})r_2\\
&=(w_{11}r_1+w_{21}r_2)+(w_{12}r_1+w_{22}r_2)\\
&=0.56+0.09=0.65=P_{\mathrm{obs}}(s_1\mid s_0),
\end{aligned}
\]
independent of \(a\). Every member of the family is therefore inert, and the
interventional value is the same for every action throughout it.
 
The model of Theorem~\ref{thm:main} sits at the boundary point
\(w_{21}=w_{12}=0\), where the linear system for \((r_1,r_2)\) given by the last two constraints has determinant \(w_{11}w_{22}-w_{21}w_{12}=0.21\neq 0\), so that its unique solution \(r_1=0.8\), \(r_2=0.3\) lies in the interior of \([0,1]\).

By continuity, all sufficiently small strictly positive values of
\(w_{21}\) and \(w_{12}\) give admissible models as well; for instance,
\(w_{11}=0.665\), \(w_{21}=w_{12}=0.035\), and \(w_{22}=0.265\)
yield \(p=0.7\), \(q_1=0.95\), \(q_2=7/60\), and
\(r_1\approx0.83\), \(r_2\approx0.23\).
At such points all the conditionals \(P(a\mid u)\) are strictly
positive, so the example does not turn on a violation of
positivity either.

The same substitution applies to each branch of \(\mathcal H_2\) in
Section~\ref{subsec:sequential}. At \(x_L\) the numbers are those above.
At \(x_R\) the boundary system has determinant
\(0.6\cdot 0.4=0.24\neq 0\) and interior solution \(r_1=0.6\),
\(r_2=0.1\), so sufficiently small positive values of \(w_{21}\) and
\(w_{12}\) are again admissible, and every such model has inert value
\(0.6\cdot 0.6+0.1\cdot 0.4=0.40\). Since \(U_1\) has \(S_1\) as its only
parent, the argument of Section~\ref{subsec:markov} is unaffected.

\section{Discussion}
\label{sec:discussion}
Theorem~\ref{thm:main} is a result about identification. It holds in the
large-sample limit, so finite samples and function approximation play no role in it. It says that even perfect knowledge of the
offline kernel does not, by itself, supply the interventional transition law. We now discuss what this means for causal RL, model-based offline methods, and artificial agency.

\subsection{Relationship to Causal RL Literature}
In Section~\ref{subsec:related} we said that our question comes before the enrichments studied in causal reinforcement learning. With
Definition~\ref{def:modelclass} in hand we can now say precisely what that means. Each of those enrichments either restricts the class \(\mathfrak M\) over which
identifiability is asked, as an explicit causal graph or a structural assumption
does, or enlarges the evidence beyond \(P_{\mathrm{obs}}\), as proxy variables,
instruments, or interventional data do. In both cases it shrinks the set of
models compatible with what the agent knows and observes, and once the class has been shrunk enough, policy-relevant interventional quantities become identifiable
\citep{bareinboim2024introcrl,deng2023causalRLsurvey,bareinboim2015bandits,zhang2020dtr,zhang2020causal}.
Theorem~\ref{thm:main} is the statement for the unrestricted class: when the offline kernel is the only interface and \(\mathfrak M\) admits arbitrary latent variables, \(P(s'\mid \doop(a),s)\) is not recovered.

Thus the distinction we want to make explicit is the following. The expression
\(P(s'\mid s,a)\) may be used as an associative summary of data, or it may be used as an interventional object. These two readings are not equivalent in general. They coincide when the right causal assumptions are in place, but those assumptions are not consequences of the offline data themselves. We note that the structure added by the causal RL literature does more than improve estimation. When it amounts to knowledge about the environment, it restricts the class \(\mathfrak M\) of Definition~\ref{def:causalagent}, and this is what can make condition~(W) attainable under an offline interface.

\subsection{Implications for Model-Based Offline RL}
Model-based offline RL methods fit a transition model
\(\hat P(s'\mid s,a)\) and then use this model in order to plan or to improve a policy \citep{Levine2020OfflineRL,prudencio2022offline,he2023offline}.
From a predictive point of view, this is a natural strategy. If the future environment behaves like the observational process that generated the data, then a good approximation of \(P_{\mathrm{obs}}(s'\mid s,a)\) can be useful in order to plan. Nothing in Theorem~\ref{thm:main} denies this.

The causal reading is stronger. It says that the learned model approximates not only the observed conditional distribution, but also the effect of acting:
\[
\hat P(s'\mid s,a) \approx P(s'\mid \doop(a),s).
\]
This stronger reading is exactly what requires additional assumptions. The two models \(\mathcal G_1\) and \(\mathcal G_2\) make this clear. Both induce the same offline kernel and, in the infinite-data limit, would lead to the same learned predictive model. But they support different interventional claims. In \(\mathcal G_1\), action \(a\) is a genuine causal handle, so planning with the learned kernel has an interventional interpretation. In \(\mathcal G_2\), the
recorded action is causally inert, so the same planning computation is only associative.

We emphasize that model-based offline RL remains a reasonable methodology; what we claim is that its causal interpretation depends on assumptions which must be stated explicitly. For example, one may assume that the environment is generated by a causal MDP in which \(A_t\) is manipulable, that there are no unobserved common causes of \(A_t\) and \(S_{t+1}\) given \(S_t\), or that the logging policy contains a form of randomization that breaks the relevant dependence on latent variables. One instance of the last assumption is worth spelling out separately. When the log is known to have been generated by a controller whose action mechanism depends only on the observed state, for example a previous agent whose randomization probabilities were recorded, causal sufficiency holds by design: the mechanism
producing \(A_t\) admits no latent common cause with \(S_{t+1}\) given
\(S_t\). This, however, is knowledge about the generating mechanism itself, which the kernel does not certify: in \(\mathcal G_2\) the induced action distribution is also a state-dependent policy \(\beta(a\mid s)\), yet it is implemented through the latent path \(S_t\to U\to A_t\). Knowing the behavior policy as a distribution therefore differs from knowing it as a mechanism, and only the latter licenses the interventional reading of the learned kernel. When these assumptions hold, the learned kernel may be read interventionally
and the usual planning arguments can be used. Theorem~\ref{thm:main} only shows that these assumptions are not obtained from the offline kernel alone.

\subsection{Connections to Statistical Identification Theory}
In statistical causal inference, identification asks whether a causal quantity, such as \(P(Y\mid \doop(X))\), can be written as a functional of an observational distribution, given a causal graph or a family of admissible graphs \citep{pearl2009causality,tian2002general,hernan2020causal,imbens2015causal}. Our setting is an instance of the same problem. The offline kernel
\(P_{\mathrm{obs}}(s',a\mid s)\) is the observational object, and
\(P(s'\mid \doop(a),s)\) is the causal target. If the compatible model class contains both causally sufficient and confounded models, then the target is not identified.

\subsection{Interpretation: What Kind of Agent is an Offline Learner?}
\label{subsec:agent-spectator}
Are offline reinforcement learning agents causal agents? In order to answer this we must separate the two conditions of Definition~\ref{def:causalagent}, which are ordinarily taken together and which the construction of Section~\ref{sec:main} pulls apart: execution, condition~(E), and warrant, condition~(W).
 
Consider execution first. The limitation established by
Theorem~\ref{thm:main} concerns what happens during learning. Once the learned policy is put to use, the agent selects \(A_t\) as a function of the observed state and, possibly, of its own randomization, and this is no longer a passive draw from the logging mechanism. In the confounded model \(\mathcal G_2\), deployment cuts the link \(U\to A_t\) that produced the logged action. Also, the do-operator is defined for any variable in the model: it replaces the mechanism which ordinarily generates that variable with an external assignment, and this
is exactly what a deployed policy does with \(A_t\). We may therefore grant condition~(E) of Definition~\ref{def:causalagent} without further discussion.
 
It may be objected that in \(\mathcal G_2\) the action is causally inert, so that calling its setting an intervention is misleading. We think this conflates two questions. One question is whether the agent sets the action variable exogenously; a different question is whether this setting makes any difference to the outcome. Setting \(A_t\) from outside is an intervention even when \(A_t\) has no effect on \(S_{t+1}\). In that case it is simply an intervention that changes nothing.
 
Justification is where the difficulty lies. The models \(\mathcal G_1\) and \(\mathcal G_2\) agree on the whole offline kernel, and therefore on every quantity that the agent is able to compute from the log, and yet they disagree on \(P(s'\mid \doop(a),s_0)\). An agent restricted to the log cannot determine which interventional law governs its own deployed actions. It must be kept in mind that this has nothing to do with estimation error, since the two models induce the same kernel already in the large-sample limit. Also, by Corollary~\ref{cor:decision},
the agent cannot even tell whether its actions differ in value.
 
We are now in a position to make the barometer comparison of
Section~\ref{sec:introduction} precise. The person who watches the needle and the weather holds a record in which low readings and storms occur together, and Woodward's point is that such a record leaves open what forcing the needle would do, because the causal claim is a claim about manipulations \citep{woodward2003making}. Our offline agent differs from that person in a single respect, which happens to be the interesting one: the needle is its own action. It will act upon the very variable that it has so far only observed, and it will do so on the strength of those observations. This is the sense in which we call offline reinforcement learning agents \emph{interventional in execution but associational in justification}.
 
Our diagnosis is close to the old dispute between evidential and causal
decision theory. In \(\mathcal G_2\) the recorded action is evidentially
informative about the outcome, since \(U\) causes both, and still the action
causes nothing. An agent that maximizes expected reward under
\(P_{\mathrm{obs}}(s'\mid s,a)\) thus evaluates its own actions by the evidential import that the logged actions carried, in the spirit of Jeffrey's evidential decision theory
\citep{jeffrey1983logic}, while the causal reading of the kernel presents this
evaluation as the one that Pearl's causal decision maker would perform
\citep{pearl2009causality}. Gibbard and Harper, Lewis, Joyce and Stern treat that dispute as a question about which of the two evaluations is the correct one for a fixed decision problem \citep{gibbard1978counterfactuals,lewis1981causal,
joyce1999foundations,stern2017interventionist}. Our situation comes earlier
than theirs, because the offline kernel does not tell the agent whether the two evaluations differ in the first place.
 
The sharpest version of the limitation operates at the level of the decision problem, and was already recorded in Corollary~\ref{cor:decision}. An offline agent that reads \(P_{\mathrm{obs}}\) causally will believe that \(a_1\) enjoys
an advantage of \(0.5\) over \(a_2\). If the environment is of the
\(\mathcal G_2\) type, the true causal advantage is zero and every policy is equally good at \(s_0\). Also, by Section~\ref{subsec:compounding}, this illusory advantage does not stay fixed: it accumulates with the planning horizon, so that the more the agent plans, the more control it credits itself with.

We want to be careful about the kind of indeterminacy this is. Within each
compatible model the causal structure is perfectly determinate, so there is
nothing metaphysically obscure here. What is left undetermined is epistemic, and it concerns something that any optimizing agent must presuppose: that choosing \(a_1\) rather than \(a_2\) can make a difference to what happens. In the notation used above, an agent that optimizes over actions presupposes that \(\Delta(s_0)\) is a causally meaningful quantity. Whether \(\Delta(s_0)>0\) is an ordinary empirical claim about the data-generating mechanism, and it can be settled, in principle, by intervening on \(A_t\); that is, by doing precisely what online interaction allows and the offline interface withholds.
 
It is worth spelling this out in the language of Theorem~3 of
\citet{GonzalezSoto2026Choosing}. There, a rational decision maker who does not know the causal structure of her environment holds a distribution \(P_{\mathcal M}\) over a family \(\mathcal M\) of candidate causal models, and evaluates each action through the mixture~\eqref{eq:cdt-unknown}. As in Corollary~\ref{cor:cdt}, we take that family to be a finite subfamily \(\mathcal M\) of the compatibility class \(\mathfrak M_{S,A}(P_{\mathrm{obs}})\) of Definition~\ref{def:modelclass}. For a likelihood constructed solely from the observational kernel, all compatible models assign the same probability to the observed state-action-next-state transitions. Consequently, such a likelihood cannot update the relative posterior odds of observationally
equivalent causal models. Bayes' rule therefore gives
\[
P_{\mathcal M}(m\mid \mathcal D_\beta)
=
P_{\mathcal M}(m),
\qquad m\in\mathcal M,
\]
provided that the likelihood uses only the observational kernel
and the candidate models belong to the same compatibility class. The inner terms \(P_m(\cdot\mid \doop(a))\) are of course well defined inside each candidate model; what the log supplies is nothing that would arbitrate among the candidates. An offline learner can therefore instantiate the criterion~\eqref{eq:cdt-unknown}
only by importing, through \(P_{\mathcal M}\), a commitment which its evidence never touches. This seems to us the cleanest way of saying what the canonical offline interface leaves undone. Condition~(W) of Definition~\ref{def:causalagent} therefore fails in exactly
the comparative sense in which it was formulated. The log does constrain each interventional law taken by itself, through the bounds of Remark~\ref{rem:bounds}; what it cannot do is separate the compatible models that disagree on whether the actions differ. 

By Corollaries~\ref{cor:universal} and~\ref{cor:equivalence}, under the
canonical interface the compatibility class always contains both the inert
model and models in which the actions differ, whatever the logged
conditionals look like, and the flat likelihood leaves the agent's
credences over these rival hypotheses exactly where the prior put them.

The consequence for agency is the following. In the sense of
Definition~\ref{def:causalagent}, full causal agency asks for both
conditions: the capacity to set a variable, and some justified access to
what setting that variable brings about. A deployed offline agent
satisfies condition~(E). Under the canonical offline interface, however,
it does not satisfy condition~(W): its log constrains what each action
could bring about, but it cannot establish that the available actions
differ in their causal consequences, nor that they are causally
equivalent, much less that one of them is strictly preferable to another.

Thus, the distinction between execution and warrant
remains essential: the agent genuinely intervenes,
but the observational log alone cannot determine
whether its interventions make a difference.
\section{Conclusion}

\label{sec:conclusion}
Without further assumptions, the offline kernel does not identify the interventional transition law. In order to prove this we constructed two finite causal models that agree on \(P_{\mathrm{obs}}(s',a\mid s)\) but disagree on \(P(s'\mid \doop(a),s)\). In one model, the action changes the next state. In the other, the action is only a proxy for a latent variable and has no causal effect. No amount of additional samples from the same logging process distinguishes between these two readings.

The result leaves untouched the usefulness of offline RL as a predictive or engineering method. The conclusion is narrower and more basic: the usual offline interface supplies associative information. A causal reading of the learned transition behavior requires assumptions that are not contained in the log itself. These may be assumptions of causal sufficiency, sequential ignorability, randomization, valid adjustment, instruments, proxies, invariance, or domain knowledge. But they must come from somewhere other than the notation \(P(s'\mid s,a)\).

The identification claim in the title follows from Theorem~\ref{thm:main} together with Corollaries~\ref{cor:universal} and~\ref{cor:equivalence}, without further assumptions: the theorem exhibits a log for which identification fails, and the corollaries show that the failure occurs for every log. The verdict on agency is more qualified. A deployed offline agent can be an interventional actor: its policy sets the action variable rather than sampling from the logging mechanism. Its justification, when based only on the offline log, remains associational in the sense that matters for choice: the log bounds what each action could do, but it does not tell the agent whether its actions differ.

A causal interpretation of an offline policy therefore requires a justification which must come from outside the log: additional knowledge or data, such as measured confounders or interventional data, or some other defensible restriction over the compatible causal models. Infinite observational data, by itself, will not provide such a justification.

\bibliography{References.bib}
\end{document}